\documentclass[conference]{IEEEtran}
\IEEEoverridecommandlockouts

\usepackage{cite}
\usepackage{amsmath,amssymb,amsfonts}
\usepackage{algorithmic}
\usepackage{graphicx}
\usepackage{textcomp}
\usepackage{xcolor}
\usepackage{booktabs}
\usepackage[caption=false,font=footnotesize]{subfig}
\usepackage[hidelinks]{hyperref}

\def\BibTeX{{\rm B\kern-.05em{\sc i\kern-.025em b}\kern-.08em
    T\kern-.1667em\lower.7ex\hbox{E}\kern-.125emX}}

\begin{document}

\title{ClimaSignal: A Multi-Platform Corpus and Multi-Task Framework for Climate and Extreme-Event Discourse}

\author{
\IEEEauthorblockN{Pouya Shaeri, Yasaman Mohammadpour}
\IEEEauthorblockA{\textit{School of Computing and Augmented Intelligence} \\
\textit{Arizona State University}\\
Tempe, AZ, USA \\
pshaeri@asu.edu, ymoham15@asu.edu}
\and
\IEEEauthorblockN{Ariane Middel}
\IEEEauthorblockA{\textit{The GAME School} \\
\textit{Arizona State University}\\
Tempe, AZ, USA \\
ariane.middel@asu.edu}
}

\maketitle

\begingroup
\renewcommand{\thefootnote}{}
\footnotetext{\textit{Data Availability:} The dataset is available to
researchers upon reasonable request, subject to applicable
platform-specific data-sharing restrictions. A data-access request
form, project website, documentation, and accompanying code will be
provided upon acceptance.}
\endgroup

\begin{abstract}
Online discourse surrounding climate and other extreme events evolves
rapidly across platforms, creating a heterogeneous data environment in
which models trained on static benchmarks may not retain their apparent
performance. We introduce ClimaSignal, a multi-task transformer
framework that jointly models sentiment, emotion, misinformation, and
stance using a shared ClimateBERT encoder with PCGrad gradient surgery.
We first integrate six public benchmark sources into a unified
189{,}821-record corpus and obtain a mean macro-F1 of 0.783, including
0.961 for stance and 0.841 for misinformation. We then construct a
contemporary multi-platform corpus containing 108{,}579 raw social-media
posts from X/Twitter, Mastodon, and Bluesky
(30{,}000/34{,}683/43{,}896), organized around five named 2026 extreme
events and a general-discourse pool, together with an independent
8{,}957-document web/news retrieval corpus. After cleaning,
deduplication, and temporal alignment, 62{,}592 contemporary posts are
integrated with the static corpus, yielding a 252{,}413-record extended corpus. The static-only model drops to 0.214 mean macro-F1 on
contemporary 2026 data and exhibits majority-class prediction collapse,
including negative Cohen's $\kappa$ on two tasks. Incorporating the
contemporary multi-platform data raises mean macro-F1 on the 2026
evaluation subset to 0.724 while preserving performance on the original
static benchmarks (0.779 vs.\ 0.783). These results show that robust
extreme-event discourse analysis is not only a modeling problem but
also a data-centric Big Data problem involving multi-source
acquisition, heterogeneous schema integration, evolving distributions,
and annotation veracity.
\end{abstract}


\section{Introduction}
\label{sec:intro}

Extreme climate events and natural hazards can trigger large and
fast-changing waves of online discourse. The 2025 Los Angeles fires,
the 2022--2023 European heatwaves, and the 2019 Australian Black Summer
bushfires each generated substantial social-media activity extending
well beyond the acute event period~\cite{shaeri2025sentiment}.
Understanding these information environments has practical relevance~\cite{erokhin2024social}:
emergency managers use social signals to assess public needs, public
health agencies monitor distress and risk communication, and
fact-checkers respond to misinformation that can amplify uncertainty
during active events~\cite{beigi2025can,shaeri2023semi}.

Existing computational approaches to climate-related social-media
discourse face two limitations central to this work. First, sentiment,
emotion, misinformation, and stance are commonly modeled independently,
despite their semantic and contextual overlap. Second, models are
predominantly developed and evaluated on static benchmark datasets
collected within fixed time periods and platform distributions. Such
evaluation provides limited evidence about whether performance persists
when models encounter contemporary discourse spanning new events,
platforms, and data distributions. This limitation is particularly
important in rapidly evolving extreme-event settings, where vocabulary,
platform communities, information quality, and discourse patterns can
shift over time~\cite{calderon2024measuring,koh2021wilds}.

We study these challenges through a multi-task model and a complementary
data-centric evaluation framework. Beyond the model architecture, we
construct and integrate a contemporary corpus spanning heterogeneous
social platforms, web/news sources, event types, collection mechanisms,
and annotation signals. From a Big Data perspective, this setting
captures several dimensions of data complexity: \emph{volume} through
large-scale collection, \emph{variety} across platforms and event
contexts, \emph{velocity} through contemporary event-driven discourse,
and \emph{veracity} through heterogeneous annotation and
misinformation signals. We use this corpus to examine how performance
obtained on static benchmarks changes when the underlying data
distribution changes~\cite{kitchin2014big}.

Our contributions are threefold. First, we introduce ClimaSignal,
a multi-task framework built around a shared ClimateBERT encoder with
task-specific heads for sentiment, emotion, misinformation, and stance,
jointly optimized using PCGrad to mitigate gradient interference.
Second, we integrate multiple public benchmark sources into a unified
multi-task corpus and construct a contemporary multi-platform corpus
spanning X/Twitter, Mastodon, and Bluesky, complemented by an
independent web/news retrieval corpus covering recent extreme events
and general climate discourse. We further provide a reproducible
multi-source data acquisition, cleaning, alignment, and
weak-supervision pipeline that reconciles heterogeneous platform
interfaces, identifiers, temporal metadata, and label sources into a
common learning representation. Finally, we identify a substantial
distribution-shift failure, showing that strong performance on
held-out static benchmarks does not necessarily transfer to
contemporary discourse and may lead to majority-class prediction
collapse. Incorporating contemporary multi-platform data substantially
improves performance under the shifted distribution while preserving
performance on the original static benchmarks.

\section{Related Work}
\label{sec:related}

\subsection{Sentiment and Emotion in Climate Discourse}

Early computational studies of climate and hazard discourse frequently
used lexicon-based sentiment methods such as VADER~\cite{hutto2014vader}
and emotion resources such as the NRC Emotion
Lexicon~\cite{mohammad2013nrc}. These approaches remain attractive for
large-scale annotation because they are inexpensive and transparent,
but their reliance on surface lexical cues makes them sensitive to
sarcasm, context, negation, and domain-specific phrasing. Conventional
machine-learning approaches improved flexibility through learned
features, while transformer-based encoders substantially reduced the
need for manual feature engineering.

ClimateBERT~\cite{webersinke2021climatebert} illustrates the value of
domain-adaptive pretraining for climate-related text. More broadly, a
recent survey by Shaeri et al.~\cite{shaeri2025sentiment} synthesizes
211 studies and identifies persistent gaps including limited multi-task
analysis, weak temporal modeling, incomplete misinformation awareness,
and insufficient evaluation beyond narrow benchmark settings. Our work
focuses on two of these practical gaps: jointly modeling multiple
discourse signals and determining how a benchmark-trained model behaves
when the underlying data source, time period, and event context change. ClimateEmote~\cite{shaericlimateemote} examines the same four
discourse dimensions: sentiment, emotion, misinformation, and
stance in climate-related social media. This line of research
motivates examining not only joint task performance but also
whether the resulting models remain effective across changing
platforms, events, and collection periods.

\subsection{Multi-Task Learning in NLP}

Multi-task learning (MTL) can improve representation sharing when
related objectives contain complementary information
\cite{liu2019multi}. Instead of training a separate encoder for
each label space, a shared encoder can learn features useful across
tasks while lightweight heads specialize for individual objectives.
This is particularly attractive for heterogeneous corpora in which
different records expose different subsets of labels.

A well-known difficulty is gradient conflict. When two task gradients
point in opposing directions, optimizing one task can degrade another.
PCGrad~\cite{yu2020gradient} mitigates this interaction by projecting
away conflicting gradient components before the optimizer update. We
apply this mechanism to four discourse tasks---sentiment, emotion,
misinformation, and stance---while masking task losses when a record
does not provide the corresponding label.
Computational efficiency is a complementary consideration for
shared-model deployment. MID-L~\cite{shaeri2025mid} investigates
input-dependent neuron selection through learned gating, while
Tri-Accel~\cite{sheibanian2025tri} combines adaptive precision,
curvature-related optimization signals, and memory-aware batch
scaling. These approaches address the computational cost of
neural learning. The present ClimaSignal configuration uses
conventional dropout, AdamW, and mixed precision; adaptive neuron
selection and resource allocation are not components of the
reported implementation.

\subsection{Misinformation and Stance in Extreme Events}

Misinformation is especially consequential during rapidly evolving
events because false or unsupported claims can spread while verified
information is still incomplete. Climate-related misinformation has
been studied through text classification, claim verification, and
fact-checking systems, including recent work exploring LLM-assisted
multimodal verification strategies~\cite{beigi2025can}. Such systems
also illustrate a broader limitation of purely linguistic
classification: determining whether a statement is credible can
require evidence beyond the post itself.

Stance detection provides a complementary signal by identifying how a
post responds to a claim or issue. SemEval stance tasks and
RumourEval~\cite{mohammad2016semeval,gorrell2019semeval} provide
important benchmarks, but these tasks are commonly evaluated in
isolation. In an extreme-event information environment, sentiment,
emotion, credibility, and stance can co-occur in the same stream.
ClimaSignal therefore treats them as related but distinct objectives
within one shared representation.

\subsection{Distribution Shift and Robustness}

Strong in-distribution performance does not guarantee performance under
naturally occurring distribution change. WILDS~\cite{koh2021wilds}
demonstrates this problem across several real-world settings, where
models that perform well on benchmark test splits can degrade under
changes in environment, institution, geography, or acquisition process.
Calderon et al.~\cite{calderon2024measuring} further distinguish
source-domain degradation from target-domain difficulty and report
substantial robustness gaps across NLP tasks.

Related questions about heterogeneous inputs and reference
distributions arise in other application domains.
HeteroWear~\cite{mohammadpour2026heterowear} investigates
sensor-aware self-supervised learning for heterogeneous wearable
activity recognition, while
PsyDrift~\cite{mohammadpour2026psydrift} studies healthy-reference
latent diffusion for anomaly scoring in autism spectrum
disorder. These studies provide cross-domain perspectives on
representation learning with heterogeneous observations and
reference-based anomaly assessment. Their application settings
differ from climate discourse; transferring such mechanisms to
social-media monitoring would require dedicated evaluation.

Our evaluation follows the same general motivation but uses a
multi-platform extreme-event setting. The static model is trained on
historical public benchmarks and is subsequently applied to
contemporary 2026 discourse. This naturally introduces multiple
simultaneous changes---time, platform, event vocabulary, source
composition, and annotation mechanism---rather than one synthetic
perturbation. We therefore interpret the experiment as a realistic
distribution-shift stress test rather than a controlled causal
decomposition of individual shift factors.

\subsection{Emerging and Decentralized Platforms}

Multi-platform analysis increasingly requires data sources beyond
traditional Twitter-derived benchmarks. Bluesky is built on the AT
Protocol, which exposes a data architecture distinct from conventional
centralized social-media systems~\cite{kleppmann2024bluesky}.
BlueTempNet~\cite{jeong2024bluetempnet} demonstrates the platform's
utility for temporally precise social-network research. Mastodon
introduces a different challenge through federation: content is
distributed across independently operated instances and public search
behavior differs from globally indexed centralized platforms.

These differences motivate treating acquisition and integration as a
first-class part of the research problem. A multi-platform corpus is
not merely a concatenation of posts; identifiers, query capabilities,
retrieval semantics, available metadata, and temporal coverage must be
normalized before the sources can participate in a common analysis.

\subsection{Environmental Context for Climate Discourse}

Environmental modeling provides complementary context for
interpreting discourse about physical hazards. For urban heat,
WebMRT~\cite{alkhaled2024webmrt} estimates mean radiant
temperature using machine learning and environmental predictors.
Multimodal physics-informed thermal
modeling~\cite{shaeri2025multimodal,shaeri2025saud} incorporates
meteorological, built-environment, and image-derived information.
Imagery-based approaches such as
OpenMRT~\cite{middel2026openmrt} and
VisionMRT~\cite{middel2026visionmrt} further connect visual
representations of urban environments with outdoor thermal
exposure modeling. Together, these approaches illustrate
physical-context information that could complement discourse
analysis. ClimaSignal's present experiments evaluate text-based
classification and do not incorporate these environmental
estimates as model inputs.

\subsection{Data Curation and Human Feedback}

Research in visual learning provides additional perspectives on
dataset construction and annotation quality.
MNIST-Gen~\cite{shaeri2025mnist} combines hierarchical semantic
organization and human feedback to construct task-specific
image datasets. Explainable human-in-the-loop
segmentation~\cite{shaeri2025explainable} investigates targeted
human corrections through critic feedback signals. These works
motivate considering structured category organization and
targeted review when designing annotation workflows. Their
methods concern visual data; the present study instead uses
text normalization, label harmonization, and distribution-level
checks for its discourse corpus.

\section{Static Benchmark Corpus}
\label{sec:data}

\subsection{Sources and Unified Representation}

We construct the static corpus from six public benchmark sources
spanning Reddit, Twitter-derived data, and news domains. The sources
provide complementary label coverage across sentiment, emotion,
misinformation, and stance. Table~\ref{tab:datasets} summarizes the
resulting corpus.

\begin{table}[t]
\caption{Static corpus summary. Task symbols indicate labels used
after harmonization into the unified task space: S=sentiment,
E=emotion, M=misinformation, St=stance.}
\label{tab:datasets}
\centering
\small
\setlength{\tabcolsep}{3.2pt}
\begin{tabular}{lcrcc}
\toprule
\textbf{Dataset} & \textbf{Year} & \textbf{Records} &
\textbf{Tasks} & \textbf{Domain} \\
\midrule
GoEmotions~\cite{demszky2020goemotions}
& 2018--21 & 54{,}263 & S,E & Reddit \\
TweetEval~\cite{barbieri2020tweeteval}
& 2017--21 & 77{,}921 & S,E,M & Twitter \\
ClimateBERT~\cite{webersinke2021climatebert}
& 2020--22 & 1{,}320 & S & News \\
ClimateFEVER~\cite{diggelmann2020climate}
& 2020--22 & 1{,}535 & M & News \\
CrisisNLP~\cite{imran2016twitter}
& 2021 & 26{,}246 & S & Twitter \\
RumourEval~\cite{gorrell2019semeval}
& 2019 & 28{,}536 & St & Twitter \\
\midrule
\textbf{Total} & & \textbf{189{,}821} & & \\
\bottomrule
\end{tabular}
\end{table}

Task coverage in Table~\ref{tab:datasets} refers to labels used after
harmonization into the unified four-task representation and does not
imply that every task label is a native annotation of every source
benchmark. Source-specific label spaces are mapped into the target task
spaces where applicable, while unavailable task labels remain masked
and contribute no loss for that task. This distinction is important
because the unified corpus combines datasets originally constructed
for different annotation objectives.

All text passes through a common preprocessing pipeline that removes
URLs and mentions, expands hashtags, normalizes Unicode, demojizes
emoji, collapses repeated characters, and removes records shorter than
five tokens. Exact duplicates are removed using a rolling hash set.
The resulting corpus is partitioned into train (132{,}873), validation
(28{,}471), and test (28{,}477) splits, stratified by source dataset.
A shared schema retains the text, source identifier, available task
labels, and masked values for tasks that are not annotated for a given
record.

\subsection{Label Coverage and Imbalance}

The six-source integration produces heterogeneous supervision rather
than a fully labeled Cartesian task matrix. Table~\ref{tab:label_stats}
shows the resulting coverage. Sentiment labels cover 75.5\% of records
and are comparatively balanced, while emotion and stance exhibit
substantial class imbalance. Misinformation labels are available for
7.6\% of the corpus.

\begin{table}[t]
\caption{Per-task label coverage and class balance in the
189{,}821-record static corpus.}
\label{tab:label_stats}
\centering
\small
\begin{tabular}{lrrr}
\toprule
\textbf{Task} & \textbf{Labeled} & \textbf{Coverage} &
\textbf{Imbalance} \\
\midrule
Sentiment & 143{,}263 & 75.5\% & 1.6$\times$ \\
Emotion & 59{,}315 & 31.2\% & 37.7$\times$ \\
Misinfo & 14{,}505 & 7.6\% & 4.9$\times$ \\
Stance & 28{,}536 & 15.0\% & 25.3$\times$ \\
\bottomrule
\end{tabular}
\end{table}

To reduce the effect of imbalance during shared training, we combine
task-specific loss weights, label smoothing, and macro-F1-based model
selection. Emotion and misinformation receive larger task weights than
sentiment and stance, and checkpoints are selected by validation
macro-F1 rather than overall accuracy.

\section{Multi-Platform Data Collection and Integration}
\label{sec:data_collection}

\subsection{Corpus Scope and Source Acquisition}

To examine contemporary distribution shift, we collected a second
corpus over a two-month window in mid-2026. The social component spans
X/Twitter, Mastodon, and Bluesky, while a separate web/news component
was retrieved through the Azure Bing Search API. Mastodon was accessed
through its public REST interfaces, Bluesky through the AT Protocol
API~\cite{kleppmann2024bluesky}, and X/Twitter through a publicly
accessible scraping-based collection pipeline. Because these access
mechanisms differ substantially, each source is collected independently
and subsequently normalized into a common representation.

This design deliberately preserves platform heterogeneity. X/Twitter
and Bluesky support free-text query workflows, Mastodon is more
naturally accessed through federated hashtag timelines, and web/news
retrieval returns document-oriented content rather than social posts.
The corpus therefore combines both content diversity and acquisition
diversity.

\subsection{Query Taxonomy}

Collection for Web, X/Twitter, and Bluesky uses a shared taxonomy with
three components: (i) twelve task-oriented categories designed to
surface content likely to contain signal for sentiment, emotion,
misinformation, or stance; (ii) sixteen hazard/domain categories
covering heat, wildfire, flood, tsunami, earthquake, drought,
hurricane, climate displacement, and related topics; and (iii) five
named-event categories corresponding to the 2026 events analyzed in
this paper. Category membership records collection intent rather than
a verified label.

\begin{table}[t]
\centering
\caption{Query taxonomy structure. Full category lists will be
provided with the collection pipeline upon acceptance.}
\label{tab:taxonomy}
\scriptsize
\setlength{\tabcolsep}{6pt}
\begin{tabular}{lcl}
\toprule
\textbf{Component} & \textbf{\#} & \textbf{Examples} \\
\midrule
Task-oriented & 12 &
sentiment\_negative, misinfo\_flagged, stance\_deny \\
Hazard/domain & 16 &
wildfire, tsunami, drought, vulnerable populations \\
Named events & 5 &
Phoenix heat, Spokane/BC/Colorado fires, Kumamoto \\
\bottomrule
\end{tabular}
\end{table}

Mastodon requires a different retrieval strategy because its public
search behavior is not equivalent to global free-text search. We use a
separate 11-category hashtag taxonomy spanning general climate
discourse, emotion-adjacent hashtags, misinformation/denial hashtags,
hazards, and regional terms. This taxonomy is intentionally coarser
than the broader free-text taxonomy used for the other sources.

\subsection{Heterogeneous Data Acquisition and Common Schema}

Each platform is handled by an independent collector and normalized
into a shared record schema. Platform-native identifiers are retained
for deduplication, while common fields capture post text, timestamp,
source platform, collection category, and available metadata.
Collectors incorporate platform-specific rate limiting, retry logic,
and incremental persistence. This design allows heterogeneous sources
to be combined without assuming a common platform interface.

X/Twitter collection was capped at 30{,}000 unique posts using a
balanced-then-fill strategy across the query taxonomy to reduce
over-representation of any single collection category. Bluesky and
Mastodon use platform-native URI identifiers for deduplication, which
is especially important for Mastodon's federated environment.

\subsection{Scale and Composition}

Table~\ref{tab:raw_scale} reports unique raw records by social platform
before cleaning. The social corpus contains 108{,}579 posts, and the
independent web/news retrieval corpus adds 8{,}957 documents. The
web/news corpus is maintained as a separate retrieval resource rather
than being counted as additional social-media posts.

\begin{table}[t]
\caption{Raw collection totals by source.}
\label{tab:raw_scale}
\centering
\small
\begin{tabular}{lr}
\toprule
\textbf{Source} & \textbf{Raw records} \\
\midrule
X/Twitter & 30{,}000 \\
Mastodon & 34{,}683 \\
Bluesky & 43{,}896 \\
\midrule
\textbf{Social platforms} & \textbf{108{,}579} \\
Web/News retrieval corpus & 8{,}957 \\
\bottomrule
\end{tabular}
\end{table}

Table~\ref{tab:new_corpus} reports the event-routed social records and
the aligned training-ready subset. Event-routed counts describe
routing assignments used during corpus construction and should not be
interpreted as a second unique-corpus total. After cleaning,
deduplication, and temporal alignment, 62{,}592 records remain in the
training-ready contemporary subset.

\begin{table}[t]
\caption{Contemporary corpus by event: routed records and aligned
training-ready records.}
\label{tab:new_corpus}
\centering
\small
\setlength{\tabcolsep}{3.5pt}
\begin{tabular}{lrr}
\toprule
\textbf{Event} & \textbf{Routed} & \textbf{Aligned} \\
\midrule
Phoenix Record Heat 2026 & 1{,}213 & 149 \\
Spokane Wildfire 2026 & 501 & 445 \\
BC Wildfire 2026 & 1{,}512 & 938 \\
Kumamoto Earthquake 2026 & 693 & 478 \\
Colorado Wildfire 2026 & 1{,}674 & 788 \\
General 2026 discourse & 108{,}617 & 59{,}794 \\
\midrule
\textbf{Total routed/aligned} & \textbf{114{,}210} &
\textbf{62{,}592} \\
\bottomrule
\end{tabular}
\end{table}

Combined with the 189{,}821-record static corpus, the extended corpus contains \textbf{252{,}413 records}.

\subsection{Preprocessing and Temporal Alignment}

Contemporary records pass through the same text-normalization pipeline
as the static corpus: URL and mention removal, hashtag expansion,
Unicode normalization, emoji demojization, repeated-character
collapsing, English-language filtering, and a five-token minimum length
threshold. Exact duplicates are removed before integration.

For the five named events, timestamps are additionally converted to
event-relative offsets and coarse disaster phases (onset, escalation,
peak, containment, and aftermath). These phase annotations support
descriptive corpus analysis but are \emph{not} used as supervision by
the four-task classifier evaluated in this paper. General 2026
discourse is treated as a flat temporal pool.

\subsection{Weak Supervision and Label Quality}

Sentiment and emotion labels for newly collected records are generated
with VADER~\cite{hutto2014vader} and an NRC Emotion Lexicon
implementation~\cite{mohammad2013nrc}. Because lexicon-based methods do
not provide direct misinformation or stance supervision, weak labels
for those tasks are derived only when a post is collected through one
of the corresponding task-oriented query categories. For example, a
post surfaced through a \textit{stance\_deny} category receives a weak
deny label. Query category is therefore a sampling-derived weak signal,
not independently verified post content.

Coverage is intentionally sparse. Of 62{,}592 aligned contemporary
records, 2{,}956 (4.7\%) receive a weak misinformation label and
3{,}730 (6.0\%) receive a weak stance label. These labels are
concentrated in the general-discourse pool; the five named-event
subsets remain masked from the misinformation and stance losses when
such supervision is unavailable.

Annotation quality is checked at the distribution level before model
training. During corpus construction, these checks exposed a degenerate
emotion-labeling failure in which nearly all records were assigned to
one class. The annotation pipeline was corrected and re-run, after
which the corpus exhibited a meaningful multi-class distribution.
This experience motivates explicit label-distribution validation as a
veracity check when weak supervision is applied at scale.

\subsection{Dataset Assembly}

After annotation and preprocessing, records from the static benchmark
sources and the contemporary corpus are normalized into a common schema
and combined into one learning representation. Missing task labels are
encoded as masked targets and excluded from the corresponding
task-specific loss, allowing records with heterogeneous annotation
coverage to participate in shared encoder training.

For the extended model, the combined 252{,}413 records are divided
using a stratified 70/15/15 split by event and available phase metadata,
yielding 176{,}672 training, 37{,}852 validation, and 37{,}889 test
records.

\subsection{Corpus Characterization}
\label{sec:corpus_analysis}

Beyond aggregate scale, we characterize the contemporary corpus across
platform vocabulary, text length, temporal activity, and weak-label
distribution. These analyses are descriptive rather than additional
model inputs, and provide direct evidence of the variety and veracity
dimensions motivating the multi-platform evaluation.

\begin{figure}[htbp]
\centering
\includegraphics[width=\columnwidth]{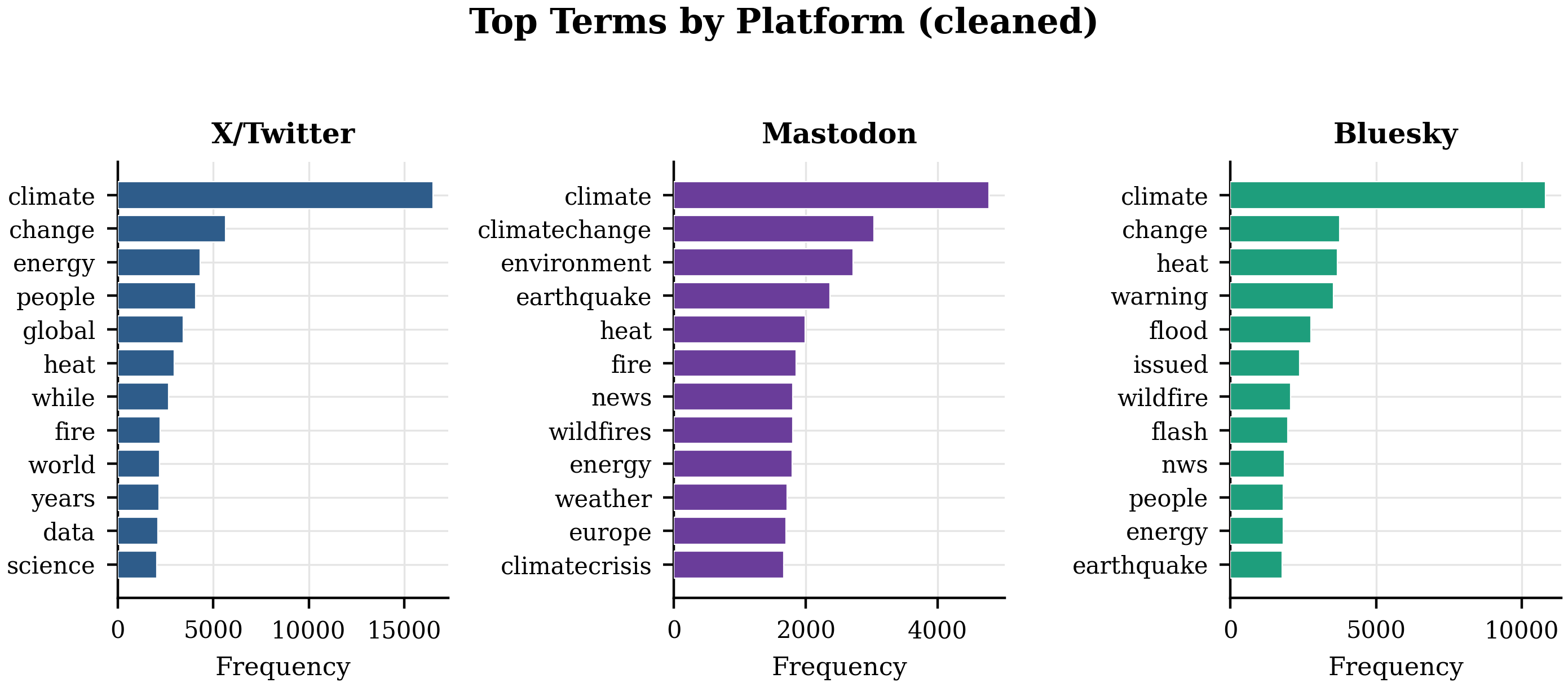}
\caption{Twelve most frequent content terms per social platform after
URL, mention, and stopword removal.}
\label{fig:top_terms}
\end{figure}

\textbf{Platform vocabulary.}
Figure~\ref{fig:top_terms} reports the twelve most frequent content
terms per platform after stripping URLs, mentions, and a
domain-specific stopword list. X/Twitter and Bluesky both place
\textit{climate} and \textit{change} among the most frequent terms,
whereas Mastodon is comparatively more hazard-oriented, with terms such
as \textit{earthquake}, \textit{wildfires}, and \textit{weather}
appearing prominently. This difference is consistent with the
platform-specific acquisition process: Mastodon is collected primarily
through topical hashtag timelines, whereas X/Twitter and Bluesky use
broader free-text queries.

\begin{figure*}[t]
\centering

\subfloat[Vocabulary by platform, sized by term frequency%
\label{fig:wordclouds}]{
  \includegraphics[width=0.65\textwidth]{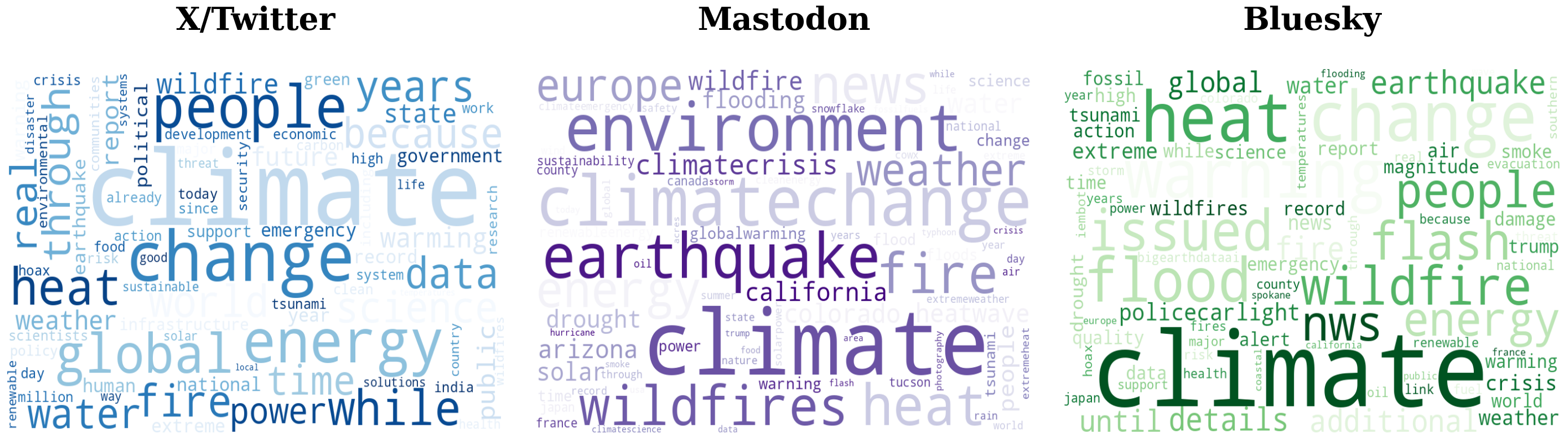}
}
\hfill
\subfloat[Post length by platform%
\label{fig:text_length}]{
  \includegraphics[width=0.31\textwidth]{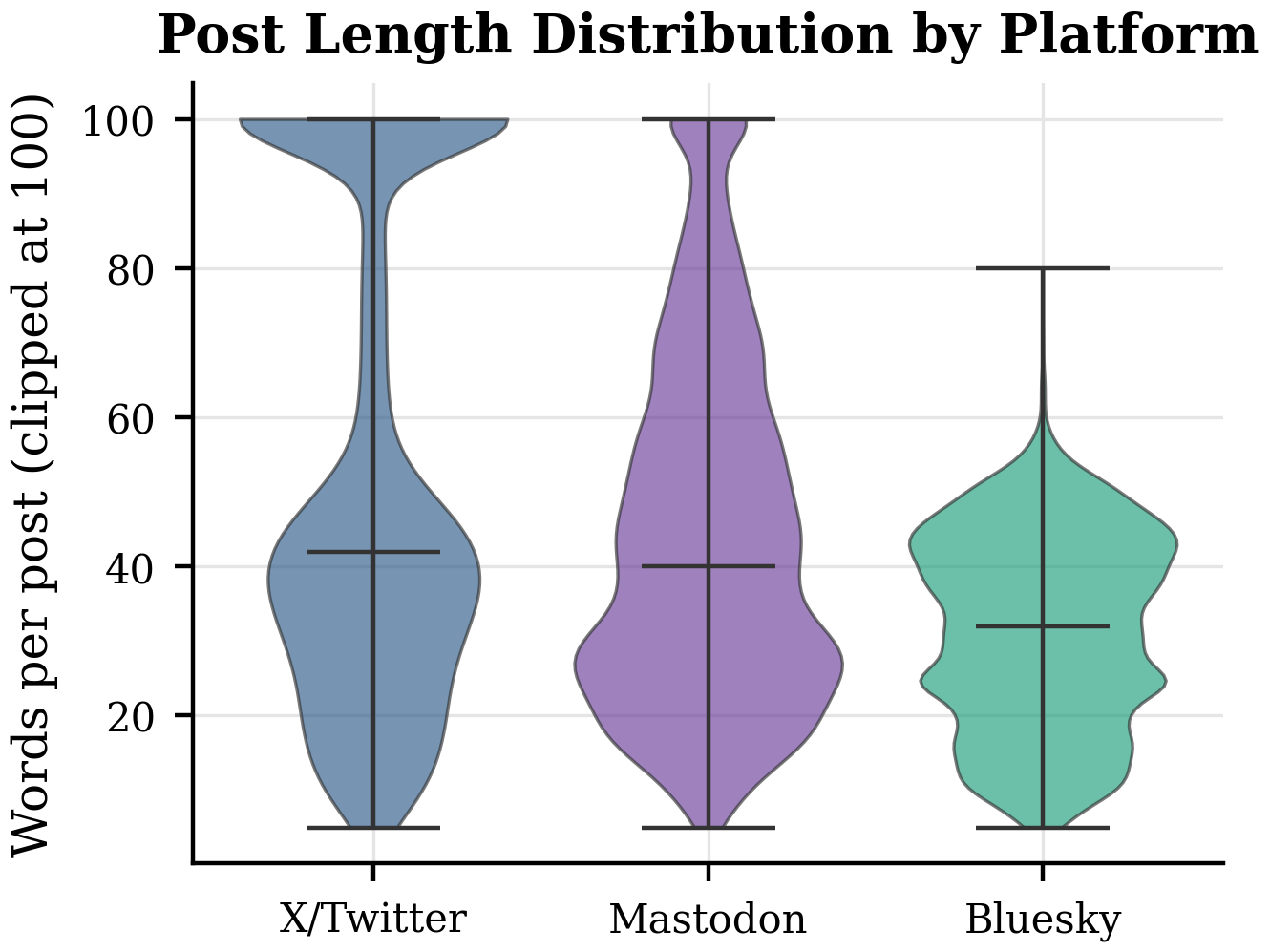}
}

\caption{Cross-platform corpus characterization: (a) qualitative
vocabulary profiles and (b) post-length distributions (word count,
clipped at 100 for readability).}
\label{fig:vocab_length}
\end{figure*}

Figure~\ref{fig:vocab_length}(a) provides a qualitative view of the
corresponding vocabulary, while Fig.~\ref{fig:vocab_length}(b)
compares post-length distributions. Median length is broadly similar
across platforms (approximately 30--40 words), but the distributional
shape differs. X/Twitter contains a broader and partly bimodal length
profile with a secondary mass toward the 100-word clipping ceiling,
whereas Bluesky is comparatively tighter. Together with the term
frequency differences, these patterns show that the platforms are not
interchangeable samples of one homogeneous text distribution.

\begin{figure}[htbp]
\centering
\includegraphics[width=\columnwidth]{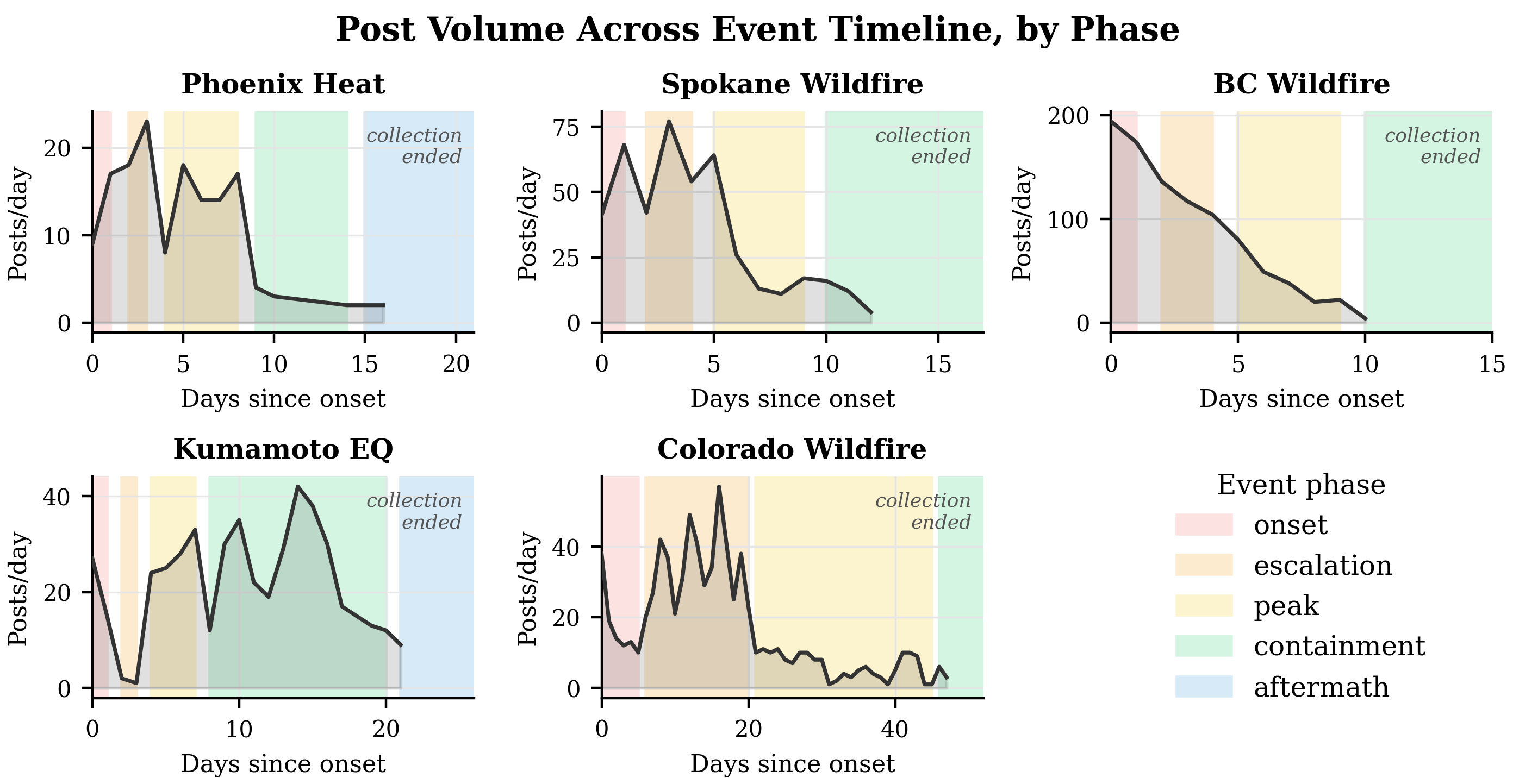}
\caption{Post volume across each named event timeline, shown with
coarse descriptive disaster phases.}
\label{fig:temporal_volume}
\end{figure}

\textbf{Temporal structure.}
Figure~\ref{fig:temporal_volume} summarizes posting volume across the
five named event timelines. Several events exhibit an
escalation-to-peak surge following onset, while Kumamoto shows more
sustained activity through later portions of the collection window,
consistent with continuing rescue and aftershock-related discussion.
These differences illustrate that event-driven social-media streams are
temporally heterogeneous rather than stationary samples from a single
distribution.

The phase shading is descriptive only: the four-task classifier does
not consume phase labels as supervision in the experiments reported
here.

\begin{figure}[htbp]
\centering
\includegraphics[width=\columnwidth]{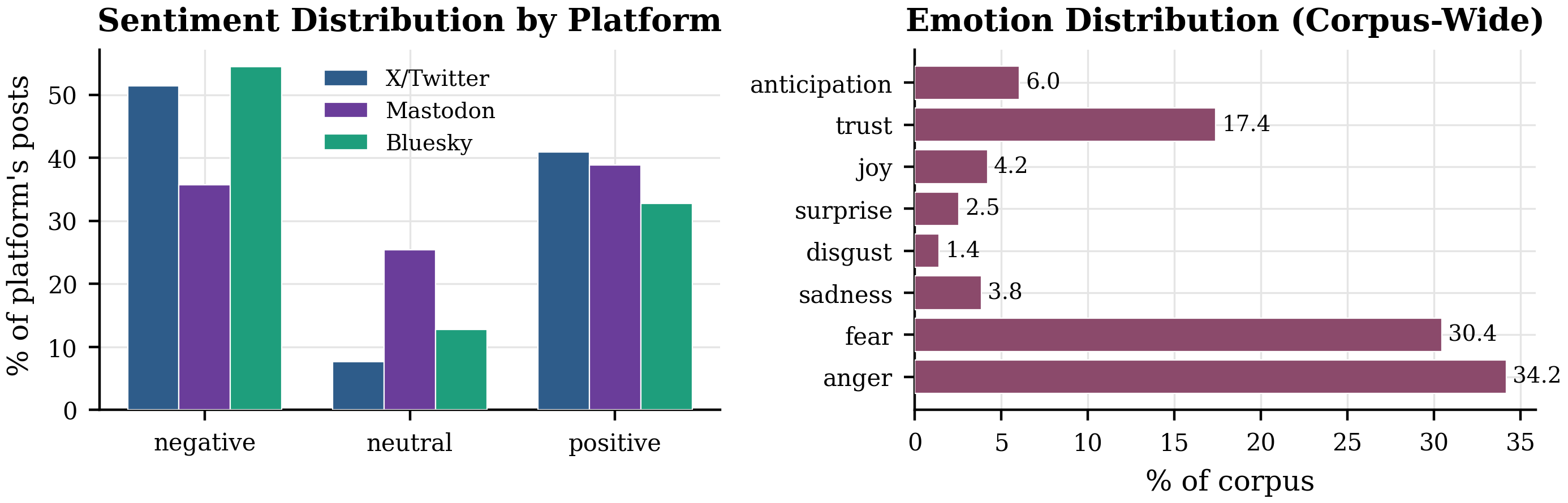}
\caption{Sentiment distribution by platform and corpus-wide emotion
distribution for the contemporary corpus.}
\label{fig:label_dist}
\end{figure}

\textbf{Weak-label distributions.}
Figure~\ref{fig:label_dist} characterizes sentiment by platform and
emotion corpus-wide for the weak-supervision pipeline. Sentiment skews
negative across all three social platforms, which is consistent with
the hazard-heavy query taxonomy. Emotion labels are distributed across
multiple classes, with anger and fear among the dominant categories,
rather than collapsing to a single class.

Beyond descriptive analysis, these distributions serve as a
data-quality diagnostic. During corpus construction, inspection of the
class distributions exposed an annotation failure that produced
degenerate single-class emotion outputs. After correcting the
annotation pipeline and regenerating the labels, the expected
multi-class distribution was recovered. This illustrates why
distribution-level validation is important when weak supervision is
applied at scale.

\section{Methodology}
\label{sec:method}

ClimaSignal uses one shared transformer encoder and four task-specific
classification heads. The architecture is held fixed between the
static-only and extended training conditions so that differences
between those models reflect the training data rather than a change in
model capacity.

\subsection{Shared Encoder and Task Heads}

We initialize the shared encoder from
\texttt{distilroberta-base-climate-f} in
ClimateBERT~\cite{webersinke2021climatebert}, a DistilRoBERTa model
pre-trained on climate-related text. Input sequences are truncated to
128 tokens and mapped to a 768-dimensional sequence representation.
The first-token representation is passed to four task-specific heads.

Each head applies dropout ($p=0.1$), a dense GELU layer projecting to
384 dimensions, and a final linear classifier. The number of output
classes is $C_k\in\{3,8,3,4\}$ for sentiment, emotion,
misinformation, and stance, respectively.

\subsection{Masked Multi-Task Objective}

For task set $\mathcal{T}$, the weighted objective is
\begin{equation}
\mathcal{L}_{\mathrm{total}}
=
\sum_{k\in\mathcal{T}}
w_k\mathcal{L}_k,
\label{eq:loss}
\end{equation}
where $w_k\in\{1.0,1.2,1.5,1.0\}$ for sentiment, emotion,
misinformation, and stance. Each $\mathcal{L}_k$ is cross entropy with
label smoothing $\epsilon=0.05$ and is computed only for records with a
valid label for task $k$. This masking mechanism allows the shared
encoder to train on records with partial task coverage.

\subsection{PCGrad Optimization}

To reduce gradient interference, we apply
PCGrad~\cite{yu2020gradient}. For task gradients $\mathbf{g}_i$ and
$\mathbf{g}_j$, if their dot product is negative, the conflicting
component is removed:
\begin{equation}
\mathbf{g}_i
\leftarrow
\mathbf{g}_i -
\frac{\mathbf{g}_i\cdot\mathbf{g}_j}
{\|\mathbf{g}_j\|^2}\mathbf{g}_j.
\label{eq:pcgrad}
\end{equation}
The corrected task gradients are then averaged before the optimizer
step.

\subsection{Training Configuration}

All experiments use AdamW with learning rate $2\times10^{-5}$, weight
decay 0.01, linear warmup over 6\% of training steps, batch size 32,
gradient accumulation over two steps (effective batch size 64), and
fp16 mixed precision. The static-only model uses early stopping on
validation macro-F1 with patience 3 and runs for 10 epochs. The
extended model uses the same architecture and optimizer configuration
and completes all 10 epochs. Model training is performed on a single
NVIDIA A100 GPU on Arizona State University's SOL HPC cluster.

\subsection{Evaluation Protocol}

We report macro-F1 as the primary metric because the task label spaces
are imbalanced and differ substantially in coverage. Macro-F1 gives
equal weight to each class within a task, preventing majority classes
from dominating the summary score. Accuracy is also reported for the
static benchmark results, and Cohen's $\kappa$ is used as a
chance-corrected agreement statistic. For cross-task summaries, we take
the arithmetic mean of the four task-level macro-F1 values.

The static evaluation uses the held-out 28{,}477-record test split.
The distribution-shift evaluation uses the 9{,}412-record
contemporary-2026 portion of the extended test split. The static-only
model has never been trained on these 2026 records, whereas the
extended model is trained after integrating contemporary data into the
larger corpus. We therefore interpret the former as an
out-of-distribution stress test and the latter as performance after
data adaptation, not as unseen-event zero-shot generalization.

In addition to aggregate task metrics, we inspect normalized confusion
matrices, class-prediction distributions, platform-level performance,
and event-level performance. These slices are intended to determine
whether a reported aggregate change is broadly distributed or is driven
by one dominant source.

\section{Experiments and Results}
\label{sec:experiments}

\subsection{Static Benchmark Performance}

Table~\ref{tab:main} reports performance on the held-out static test
split. ClimaSignal reaches a mean macro-F1 of 0.783 and mean Cohen's
$\kappa$ of 0.706. Stance is the strongest task
(macro-F1${=}0.961$), followed by misinformation
(macro-F1${=}0.841$), while emotion remains the most difficult task
under the severe class imbalance described in
Section~\ref{sec:data}.

\begin{table}[t]
\caption{Static test-set performance across the four tasks
($n=28{,}477$).}
\label{tab:main}
\centering
\small
\setlength{\tabcolsep}{3pt}
\renewcommand{\arraystretch}{0.88}
\begin{tabular}{lcccp{3.6cm}}
\toprule
\textbf{Task} & \textbf{Macro-F1} & \textbf{Acc.} &
$\boldsymbol{\kappa}$ & \textbf{Per-class F1} \\
\midrule
Sentiment & \textbf{0.753} & 0.764 & 0.638 &
neg=.77, neu=.68, pos=.82 \\
Emotion & \textbf{0.577} & 0.688 & 0.563 &
ang=.60, fear=.54, sad=.63, dis=.45, sur=.41,
joy=.74, trust=.77, ant=.48 \\
Misinfo & \textbf{0.841} & 0.792 & 0.645 &
mis=.74, cred=.79, unc=.99 \\
Stance & \textbf{0.961} & 0.987 & 0.977 &
sup=.91, deny=.96, query=.99, com=.99 \\
\midrule
\textbf{Mean} & \textbf{0.783} & & \textbf{0.706} & \\
\bottomrule
\end{tabular}
\end{table}

Table~\ref{tab:comparison} compares ClimaSignal with independently
fine-tuned single-task BERT and ClimateBERT baselines. The multi-task
configuration produces the highest macro-F1 on all four tasks and
improves mean macro-F1 from 0.755 for single-task ClimateBERT to 0.783.
These results are consistent with beneficial cross-task representation
sharing under the joint configuration.

\begin{table}[t]
\caption{Macro-F1 comparison with single-task baselines. All models use
the same static train/test split.}
\label{tab:comparison}
\centering
\small
\setlength{\tabcolsep}{2.5pt}
\begin{tabular}{lccccc}
\toprule
\textbf{Model} & \textbf{Sent.} & \textbf{Emo.} &
\textbf{Misinfo} & \textbf{Stance} & \textbf{Mean} \\
\midrule
BERT$_s$~\cite{devlin2019bert}
& .710 & .510 & .790 & .910 & .730 \\
ClimateBERT$_s$~\cite{webersinke2021climatebert}
& .730 & .540 & .810 & .940 & .755 \\
\textbf{ClimaSignal}
& \textbf{.753} & \textbf{.577} & \textbf{.841}
& \textbf{.961} & \textbf{.783} \\
\bottomrule
\end{tabular}

\vspace{2pt}
\par\raggedright
\footnotesize\textit{Note:} Subscript $_s$ denotes a single-task model.
\end{table}

\subsection{Learning Dynamics and Task Difficulty}

\begin{figure}[htbp]
\centering
\includegraphics[width=0.95\columnwidth]{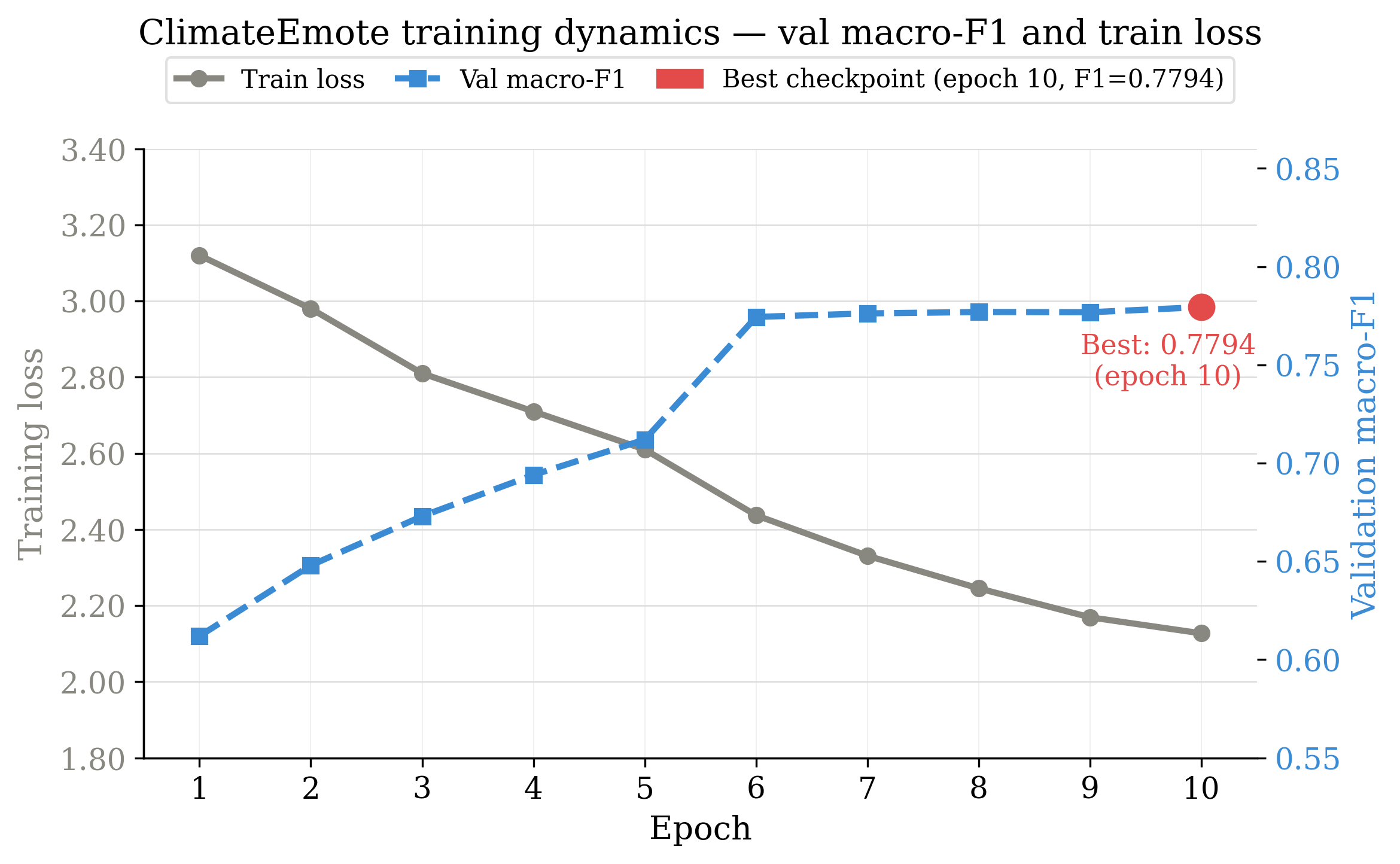}
\vspace{0.5em}

\includegraphics[width=0.90\columnwidth]{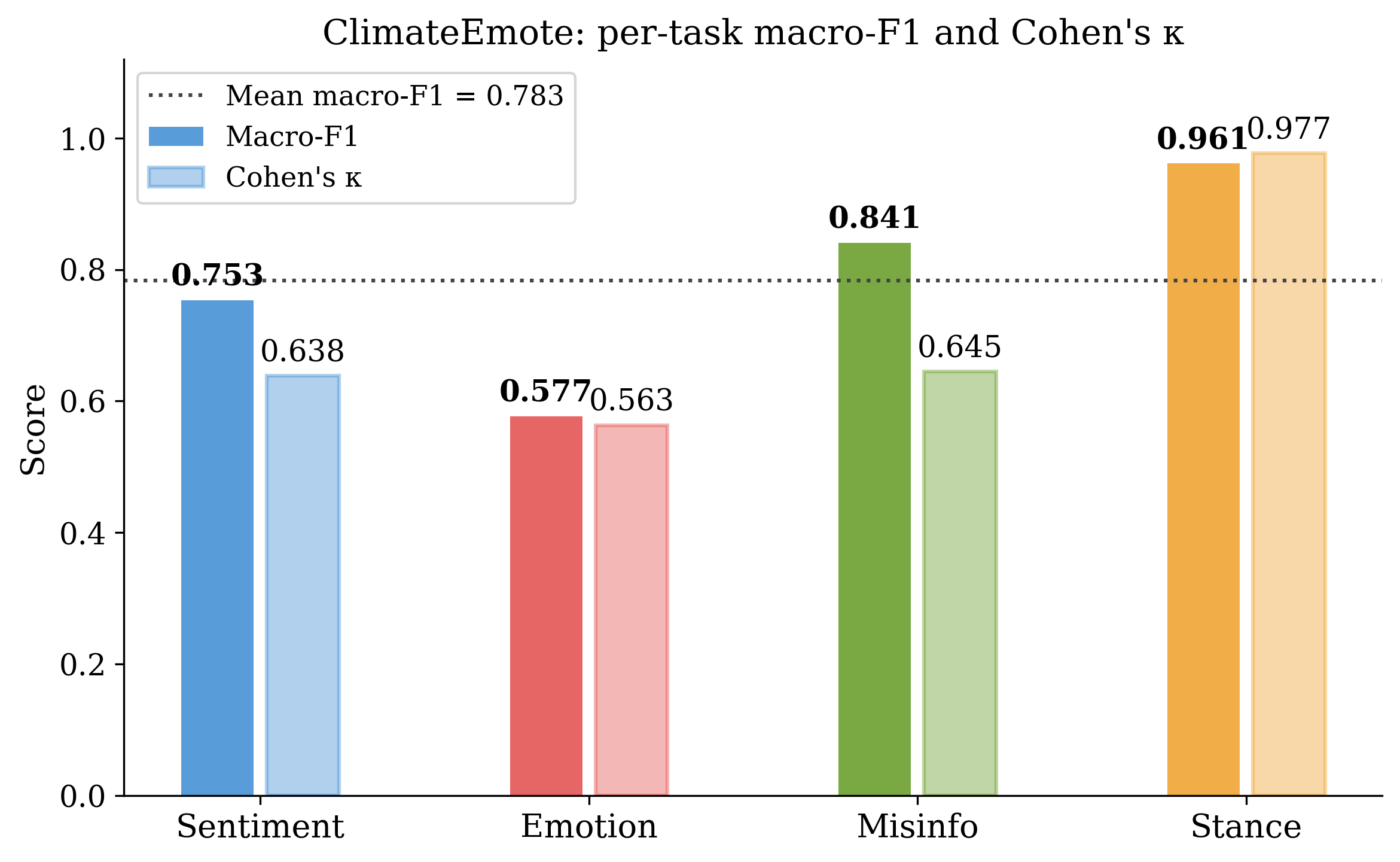}

\caption{Top: training loss and validation macro-F1 across 10 epochs
for the static-only model, with best validation macro-F1 of 0.779 at
epoch~10. Bottom: held-out test performance by task, showing the
contrast between high stance/misinformation performance and the more
difficult emotion task.}
\label{fig:results_overview}
\end{figure}

Figure~\ref{fig:results_overview} (top) shows the static-only model's
training loss and validation macro-F1 over 10 epochs. Training loss
decreases from approximately 3.12 to 2.13 while validation macro-F1
continues to improve, reaching its best observed value of 0.779 at
epoch~10. Importantly, the validation curve does not exhibit a
late-epoch deterioration over the observed training window, supporting
the use of the final checkpoint selected by validation macro-F1.

Figure~\ref{fig:results_overview} (bottom) places the four tasks on a
common scale using macro-F1 and Cohen's $\kappa$. Stance is the
strongest task (macro-F1${=}0.961$, $\kappa{=}0.977$), followed by
misinformation (0.841, 0.645) and sentiment (0.753, 0.638). Emotion is
the most difficult task at 0.577 macro-F1, consistent with its
37.7$\times$ class-imbalance ratio. This visualization is useful
because the overall mean of 0.783 hides substantial variation in task
difficulty.

\subsection{Confusion Matrix Analysis}

\begin{figure}[htbp]
\centering
\includegraphics[width=\columnwidth]{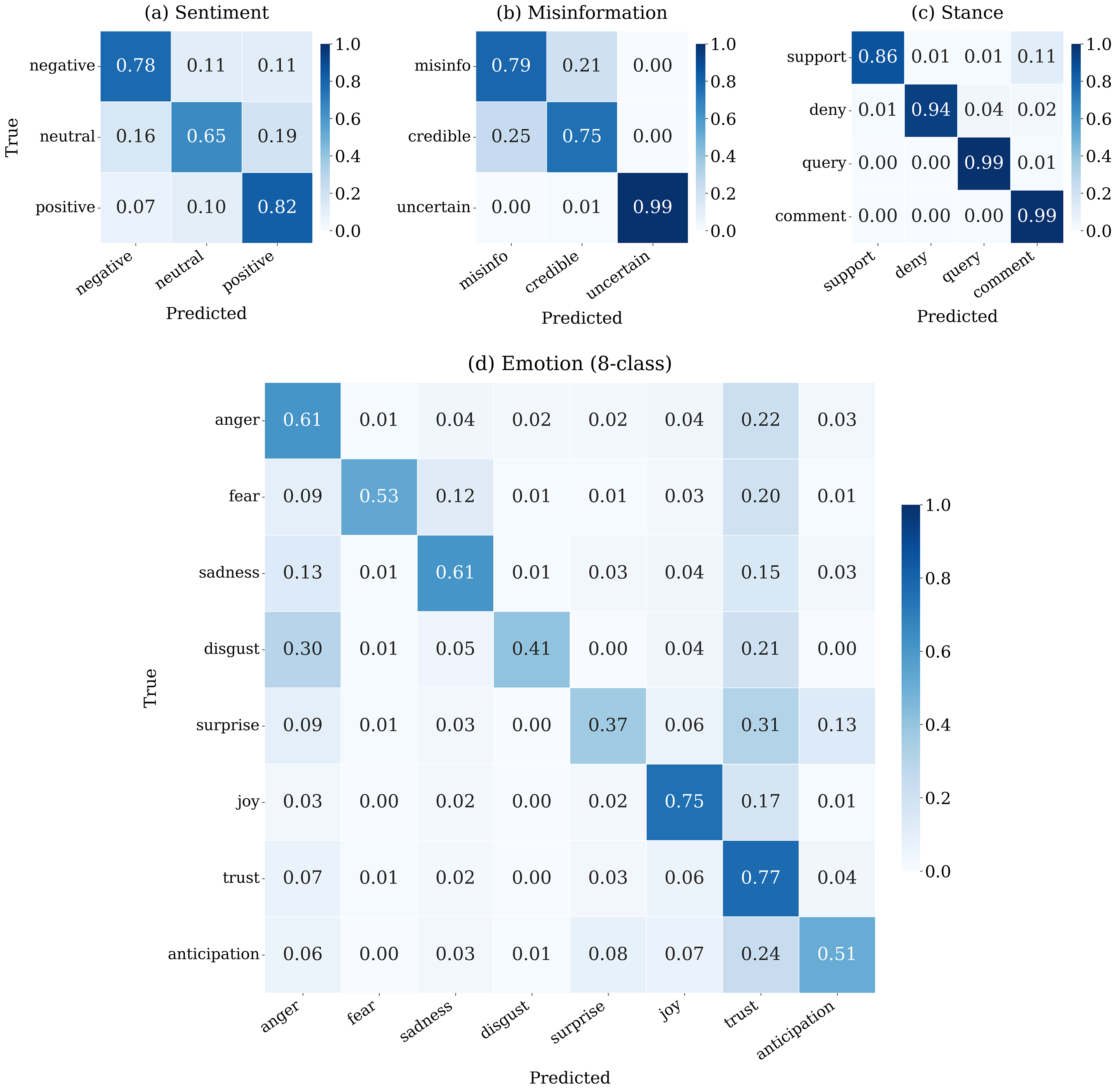}
\caption{Normalized confusion matrices for all four ClimaSignal tasks
on the held-out test set (28{,}477 samples). Values represent
row-normalized recall per class. (a) Sentiment, (b) misinformation,
(c) stance, and (d) emotion.}
\label{fig:confusion}
\end{figure}

Figure~\ref{fig:confusion} presents row-normalized confusion matrices
for all four static-corpus tasks and reveals several task-specific error
patterns that are obscured by aggregate macro-F1.

\textbf{Sentiment.}
Positive and negative examples are the most clearly separated classes
(approximately 0.82 and 0.78 recall, respectively). Neutral is more
difficult, with recall around 0.65 and errors distributed toward both
negative and positive predictions. This is consistent with the
linguistic ambiguity of neutral social-media text, where factual
descriptions can still contain affective markers.

\textbf{Emotion.}
Trust (0.77 recall) and joy (0.75) are among the strongest emotion
classes. Disgust (0.41) and surprise (0.37) are more frequently
confused, particularly with anger and trust. Fear also shows partial
confusion with sadness and trust. These errors are consistent with
lexical overlap among affectively adjacent categories and with the much
higher imbalance observed for the eight-class emotion task.

\textbf{Misinformation.}
The uncertain class reaches approximately 0.99 recall.
Misinformation and credible content are more difficult to separate,
showing approximately symmetric confusion between the two categories.
This pattern is important for interpretation: high performance on the
uncertain class does not imply that factual credibility can always be
determined from surface linguistic cues alone, which is consistent
with the broader misinformation literature~\cite{beigi2025can}.

\textbf{Stance.}
Query and comment are classified with approximately 0.99 recall, while
deny remains strong at approximately 0.94. Support is the weakest stance
class (approximately 0.86 recall), with most remaining error directed
toward comment. This pattern is plausible because supportive statements
can appear as ordinary affirmative commentary without explicit stance
markers.

\subsection{Static Performance After Corpus Extension}

We train a second model with identical architecture and optimization
settings on the 252{,}413-record extended corpus. Its validation
macro-F1 rises from 0.647 at the beginning of training to 0.771 by
epoch~10 without a late-epoch decline. To determine whether the
contemporary data displaces performance on the original benchmarks,
Table~\ref{tab:extended_vs_static} evaluates the extended model on the
static-benchmark portion of its held-out test split.

Performance remains essentially unchanged: 0.779 mean macro-F1 versus
0.783 for the static-only model. The per-task changes are also small:
sentiment decreases from 0.753 to 0.749, emotion from 0.577 to 0.568,
and misinformation from 0.841 to 0.830, while stance increases from
0.961 to 0.968. Thus, incorporating the contemporary data substantially
changes the training distribution without producing a corresponding
loss of performance on the original static benchmark portion.

\begin{table}[t]
\caption{Static-benchmark performance before and after incorporating
the contemporary corpus.}
\label{tab:extended_vs_static}
\centering
\small
\setlength{\tabcolsep}{2.8pt}
\begin{tabular}{lccccc}
\toprule
\textbf{Model} & \textbf{Sent.} & \textbf{Emo.} &
\textbf{Misinfo} & \textbf{Stance} & \textbf{Mean} \\
\midrule
Static-only & .753 & .577 & .841 & .961 & .783 \\
Extended & .749 & .568 & .830 & .968 & .779 \\
\bottomrule
\end{tabular}
\end{table}

\subsection{Distribution Shift on Contemporary 2026 Discourse}

We next quantify the effect of temporal, platform, and event
distribution shift by applying the static-only model, which has never
been exposed to 2026 data, to the contemporary evaluation subset. We
compare this failure mode with the extended model trained after
incorporating the newly collected data. Table~\ref{tab:shift_main}
shows a substantial gap: the static-only model achieves only 0.214 mean
macro-F1, whereas the extended model reaches 0.724.

\begin{table}[t]
\caption{Performance on the contemporary 2026 evaluation subset
($n=9{,}412$).}
\label{tab:shift_main}
\centering
\small
\setlength{\tabcolsep}{2.8pt}
\begin{tabular}{lccccc}
\toprule
\textbf{Model} & \textbf{Sent.} & \textbf{Emo.} &
\textbf{Misinfo} & \textbf{Stance} & \textbf{Mean} \\
\midrule
Static-only & .437 & .147 & .189 & .084 & .214 \\
Extended & .762 & .464 & .842 & .828 & .724 \\
\bottomrule
\end{tabular}
\end{table}

Agreement statistics expose the severity of the static model's failure:
Cohen's $\kappa$ is ${-}0.001$ for misinformation and ${-}0.022$ for
stance on the contemporary subset. Because these contemporary labels
include weakly supervised reference labels, we interpret these values
as agreement with the evaluation labels rather than as evidence of
independently verified factual correctness.

\subsection{Majority-Class Prediction Collapse}

The distribution shift is not merely a uniform reduction in confidence.
Table~\ref{tab:pred_collapse} shows the stance prediction distribution
for 3{,}703 Bluesky examples. The static-only model predicts
\textit{comment} for 3{,}136 examples (approximately 85\%) and rarely
predicts support or deny. This mirrors the dominance of
\textit{comment} in the RumourEval stance data and indicates a
majority-class collapse under the shifted input distribution. The
extended model produces a substantially less concentrated prediction
profile.

\begin{table}[t]
\caption{Stance prediction distribution on 2026 Bluesky data
($n=3{,}703$).}
\label{tab:pred_collapse}
\centering
\small
\setlength{\tabcolsep}{3.3pt}
\begin{tabular}{lrrrr}
\toprule
\textbf{Model} & \textbf{support} & \textbf{deny} &
\textbf{query} & \textbf{comment} \\
\midrule
Static-only & 67 & 155 & 345 & 3{,}136 \\
Extended & 697 & 857 & 955 & 1{,}194 \\
\bottomrule
\end{tabular}
\end{table}

\subsection{Platform- and Event-Level Heterogeneity}

We next disaggregate contemporary performance by source platform and by
event. The goal is to determine whether the aggregate gain is driven by
one dominant subset or appears across heterogeneous slices of the
corpus.

Table~\ref{tab:by_platform} reports mean macro-F1 by social platform.
The extended model improves performance on all three sources:
X/Twitter increases from 0.189 to 0.594, Mastodon from 0.267 to 0.634,
and Bluesky from 0.225 to 0.722. Notably, the static-only model
performs worst on X/Twitter even though Twitter-derived datasets are
heavily represented in the static corpus through TweetEval, RumourEval,
and CrisisNLP. It performs somewhat better on Mastodon, a platform
absent from the static training sources. This indicates that the
observed degradation cannot be explained by platform novelty alone.

\begin{table}[t]
\caption{Mean macro-F1 by platform on contemporary 2026 test data.}
\label{tab:by_platform}
\centering
\small
\setlength{\tabcolsep}{6pt}
\begin{tabular}{lrrr}
\toprule
\textbf{Model} & \textbf{X/Twitter} & \textbf{Mastodon} &
\textbf{Bluesky} \\
\midrule
Static-only & 0.189 & 0.267 & 0.225 \\
Extended & 0.594 & 0.634 & 0.722 \\
\bottomrule
\end{tabular}
\end{table}

Table~\ref{tab:by_event} reports the corresponding event-level slices.
The same qualitative pattern appears across every reported event: the
extended model outperforms the static-only model. The improvement ranges
from 0.268 macro-F1 for Phoenix and Spokane to 0.508 for the general
2026 pool.

\begin{table}[t]
\caption{Mean macro-F1 by named event and general 2026 discourse.}
\label{tab:by_event}
\centering
\small
\setlength{\tabcolsep}{4.0pt}
\begin{tabular}{lrrr}
\toprule
\textbf{Event} & \textbf{$n$} & \textbf{Static-only} &
\textbf{Extended} \\
\midrule
Phoenix Record Heat & 27 & 0.364 & 0.632 \\
Spokane Wildfire & 72 & 0.302 & 0.570 \\
BC Wildfire & 144 & 0.240 & 0.723 \\
Kumamoto Earthquake & 76 & 0.145 & 0.489 \\
Colorado Wildfire & 123 & 0.273 & 0.544 \\
General 2026 discourse & 8{,}970 & 0.215 & 0.723 \\
\bottomrule
\end{tabular}
\end{table}

Absolute difficulty also varies substantially across events. The
static-only model ranges from 0.145 macro-F1 on Kumamoto to 0.364 on
Phoenix, whereas the extended model ranges from 0.489 to 0.723 across
the named-event subsets. These differences reinforce the need for
slice-level reporting: a single aggregate score can obscure substantial
variation in event difficulty.

The general-discourse pool is substantially larger than any individual
named-event subset. We therefore report both aggregate and event-level
results rather than allowing the largest pool to stand in for all event
behavior. Event vocabulary, source composition, label availability, and
sample size vary substantially across the corpus, which is itself part
of the heterogeneous-data challenge considered in this work.

\section*{Discussion}
\label{sec:discussion}

The central finding of this study is that strong performance on static
benchmarks does not necessarily persist under contemporary
multi-platform data. ClimaSignal achieves 0.783 mean macro-F1 on the
static held-out test set, but the static-only model falls to 0.214 on
newly collected 2026 discourse and exhibits majority-class prediction
collapse. On the Bluesky stance subset, for example, the model predicts
\textit{comment} for roughly 85\% of examples, indicating a loss of
class discrimination rather than a small uniform performance drop.
These results show that conventional in-distribution evaluation can
substantially overestimate robustness under evolving information
environments.

The contemporary corpus also introduces substantial heterogeneity
across X/Twitter, Mastodon, Bluesky, web/news sources, event timelines,
vocabulary, text length, and collection mechanisms. The corpus
visualizations support these differences, although they do not isolate
which individual factor causes the observed degradation. After
contemporary records are incorporated into training, mean macro-F1 on
the 2026 evaluation subset rises to 0.724 while performance on the
original static benchmark portion remains essentially unchanged
(0.779 vs.\ 0.783). This suggests that broadening the training
distribution can improve performance on contemporary discourse without
materially sacrificing the original benchmark capability.

The static results further show that a shared encoder can support four
related tasks despite heterogeneous label coverage. ClimaSignal
improves mean macro-F1 over the single-task ClimateBERT baseline
(0.783 vs.\ 0.755), although the present experiments do not isolate the
specific contribution of PCGrad from the broader multi-task
configuration. Task difficulty also varies substantially: stance
achieves 0.961 macro-F1, whereas emotion reaches 0.577 and exhibits
greater class confusion and imbalance.

Weak supervision enables large-scale contemporary corpus construction
but introduces an important veracity limitation. Query-derived
misinformation and stance labels are not equivalent to independent
human verification and may contain collection-related correlations.
Accordingly, contemporary results for these tasks should be interpreted
as agreement with weakly supervised reference labels rather than fully
verified fact-checking accuracy. Distribution-level inspection also
proved useful for annotation quality control by identifying a
degenerate emotion-labeling failure before model training.

An application direction is to place discourse summaries alongside
local environmental observations.
OpenIoTwx~\cite{Shaeri2026} provides a low-cost, modular platform
for environmental monitoring, with construction and configuration
guidance available through its GitHub Pages
documentation~\cite{ncar2026openiotwx}. Building on the first
author's ongoing role as a core contributor to OpenIoTwx,
a practical extension would be to integrate ClimaSignal into the
web platform's codebase and analysis
features~\cite{openiotwx_website}, presenting discourse summaries
alongside environmental observations, forecasts, and community
information. This integration could support investigation of
relationships between observed conditions and public responses,
subject to appropriate spatial and temporal alignment, and
remains a direction for future evaluation.

Overall, the challenge extends beyond corpus size. Heterogeneous access
mechanisms, platform structures, temporal dynamics, partial label
coverage, and annotation reliability correspond to the Big Data
dimensions of volume, variety, velocity, and veracity. The results
therefore suggest that robust extreme-event discourse analysis requires
both effective model design and continued attention to the evolving
data distribution on which the model operates.

\section*{Limitations}
\label{sec:limitations}

The study has several limitations related to label distribution and
corpus construction. Emotion and stance exhibit substantial class
imbalance (37.7$\times$ and 25.3$\times$, respectively), and although
task weighting, label smoothing, and macro-F1-based checkpoint
selection reduce its effect, rare classes remain challenging,
particularly for emotion. In addition, the static corpus combines
datasets originally developed for different tasks and label taxonomies,
requiring source-specific harmonization into a unified representation.
Unavailable task labels are therefore masked during training, and not
every task label should be interpreted as a native annotation from the
original source benchmark. This harmonization is necessary for joint
training, but it may also introduce task-specific mapping assumptions
that are not present in the original datasets.

Contemporary supervision introduces an additional limitation.
Misinformation and stance labels are sparse, covering 4.7\% and 6.0\%
of aligned contemporary records, respectively, and are derived from
collection-query categories rather than independent content
verification. These scores may therefore partly reflect correlations
introduced by the collection process, and stronger factual claims would
require human- or independently verified evaluation data. Moreover, the
extended model is trained after incorporating contemporary records, so
its 2026 results should be interpreted as performance after data
adaptation rather than zero-shot generalization to entirely unseen
events or platforms. Event sizes are also uneven, with the general 2026
pool substantially larger than the named-event subsets, motivating our
use of both aggregate and event-level reporting. As a result, the
event-level results are most appropriately interpreted as evidence of
consistent trends across heterogeneous slices rather than equally
powered comparisons across events.

Finally, the data sources differ in their access mechanisms:
X/Twitter relies on a scraping-based collection workflow, whereas
Mastodon, Bluesky, and web/news retrieval use documented public
interfaces, which affects exact reproducibility and requires
platform-specific handling. Event-relative phase metadata are used only
for descriptive analysis rather than as supervision, and the present
experiments do not evaluate phase-conditioned prediction. The corpus is
also restricted to English-language content from three social
platforms and web/news sources; consequently, the results should not be
assumed to transfer unchanged to multilingual settings or platforms
with substantially different content and interaction structures.

\section{Conclusion}
\label{sec:conclusion}

We presented ClimaSignal, a multi-task framework for sentiment,
emotion, misinformation, and stance classification together with a
multi-source corpus construction and evaluation pipeline. On the
unified 189{,}821-record static corpus assembled from six public
benchmark sources, ClimaSignal achieves 0.783 mean macro-F1 and 0.706
mean Cohen's $\kappa$, with particularly strong performance on stance
(macro-F1${=}0.961$) and misinformation (macro-F1${=}0.841$). We then
construct a contemporary corpus containing 108{,}579 social-media posts
from X/Twitter, Mastodon, and Bluesky, complemented by an independent
8{,}957-document web/news retrieval corpus. After cleaning,
deduplication, and temporal alignment, 62{,}592 contemporary records are
integrated with the static data, producing a 252{,}413-record extended
learning corpus spanning five named 2026 extreme events and broader
climate discourse.

The distribution-shift evaluation provides the central result of the
study: the static-only model falls from 0.783 mean macro-F1 on its
in-domain benchmark test set to 0.214 on contemporary 2026 discourse
and exhibits systematic majority-class prediction collapse. After
incorporating contemporary multi-platform data into training, the
extended model reaches 0.724 mean macro-F1 on the 2026 evaluation
subset while largely preserving performance on the original static
benchmarks (0.779 vs.\ 0.783), with improvements observed across all
three social platforms and reported event slices. These findings show
that robust extreme-event discourse analysis is both a modeling and a
Big Data problem involving heterogeneous acquisition, schema
integration, evolving distributions, partial supervision, and
annotation veracity, and they motivate future work on independently
verified misinformation labels, multilingual collection, temporal
modeling, and continuously updated robustness evaluation.


\bibliographystyle{IEEEtran}
\bibliography{references}

\end{document}